\documentclass[11pt]{article}
\usepackage[]{acl}
\usepackage{times}
\usepackage{latexsym}
\usepackage[T1]{fontenc}
\usepackage[utf8]{inputenc}
\usepackage{microtype}
\usepackage{inconsolata}
\usepackage{graphicx}

\usepackage{algorithm}
\usepackage{algorithmic}
\usepackage{graphicx}
\usepackage[most]{tcolorbox}
\usepackage{newfloat}
\usepackage{listings}
\usepackage{bibentry}
\usepackage{enumitem}
\usepackage{xcolor}
\usepackage{multirow}
\DeclareCaptionStyle{ruled}{labelfont=normalfont,labelsep=colon,strut=off} 
\floatstyle{ruled}
\newfloat{listing}{tb}{lst}{}
\floatname{listing}{Listing}

\lstdefinelanguage{json}{
    basicstyle=\ttfamily\footnotesize,
    numbers=none,
    numberstyle=\tiny\color{gray},
    stepnumber=1,
    numbersep=8pt,
    showstringspaces=false,
    breaklines=true,
    frame=single,
    backgroundcolor=\color{gray!5},
    literate=
     *{0}{{{\color{blue}0}}}{1}
      {1}{{{\color{blue}1}}}{1}
      {2}{{{\color{blue}2}}}{1}
      {3}{{{\color{blue}3}}}{1}
      {4}{{{\color{blue}4}}}{1}
      {5}{{{\color{blue}5}}}{1}
      {6}{{{\color{blue}6}}}{1}
      {7}{{{\color{blue}7}}}{1}
      {8}{{{\color{blue}8}}}{1}
      {9}{{{\color{blue}9}}}{1}
      {:}{{{\color{black}:}}}{1}
      {,}{{{\color{black},}}}{1}
      {"}{{{\color{teal}"}}}{1},
}
\title{Verification of Thoughts: Leveraging Intermediate Thoughts for Unsupervised LLM Output Verification}

  \author{
  Aniya Aggarwal, Shivangi Bithel, Ankush Gupta, Arvind Agarwal\\
  IBM Software Innovation Lab, India \\
  \texttt{\{aniyaagg,shivangibithel,ankushgupta,arvagarw\}@in.ibm.com}
}

\begin{document}
\maketitle
\begin{abstract}
Verifying the factual accuracy of LLM-generated answers, particularly for complex questions involving multi-step reasoning over structured data with implicit assumptions, remains challenging. Existing methods often rely on ground-truth answers or do not scale to large tables. We propose an unsupervised, scalable, and automated evaluation framework that assesses factual correctness by using LLM's own reasoning steps, e.g. Chain-of-Thought, which consist of intermediate steps the model follows to reach its final answer. These steps guide the evaluation of whether the answer is logically derived and grounded in the data. Our approach outperforms existing baselines, offering a scalable, interpretable, and unsupervised solution to validate LLM outputs in data-rich tasks.
\end{abstract}
\section{Introduction}
Large Language Models (LLMs) excel at many NLP tasks, including table question answering (Table QA), but their outputs often exhibit inconsistent correctness and reasoning, posing risks in high-stakes domains such as finance and healthcare. Traditionally, \textit{supervised offline evaluation} methods compare LLM outputs against benchmark datasets with ground-truth annotations, but are retrospective and passive, offering no actionable feedback during deployment and no ability to intercept errors at inference time. In contrast, \textit{unsupervised online evaluation} verifies individual output's correctness at inference time, enabling real-time intervention, correction, or escalation-critical for deploying reliable and trustworthy LLMs in production.

Recent evaluation methods like \textit{LLM-as-a-judge} increasingly use LLMs themselves as evaluators and assess output quality via prompt-based comparisons or entailment checks \cite{gu2025surveyllmasajudge}, but typically rely only on prompt information, including table data \cite{nguyen2025interpretable} or the evaluator’s internal knowledge \cite{cove}, limiting their use on large or external tables. In table QA, reliable evaluation typically requires access to the same structured data used by the original system, which many evaluators lack. While BI-Bench \cite{bibench} support unsupervised evaluation for real-world table QA, it focuses only on final answers, ignoring underlying reasoning.

Meanwhile, modern LLMs can generate rich intermediate reasoning traces, often via Chain-of-Thought (CoT) prompting \cite{cot_prompting}, or, in table QA, through structured methods like chain-of-table transformations \cite{wang2024chainoftable}, plan-based decomposition \cite{nguyen2025interpretable, tart}, and tabular CoT \cite{table_llm, ziqi-lu-2023-tab, 10942246}—improving accuracy, interpretability, and user trust.
However, CoT reasoning is not inherently reliable, motivating evaluation of the reasoning process itself rather than just final answers. Note that these methods focus only on answer generation rather than evaluation.

Prior work on reasoning evaluation has introduced step-level metrics and evaluators, such as ROSCOE \cite{roscoe2023} and RECEVAL \cite{Prasad2023ReCEvalER}, but these rely on human-annotated reasoning chains and scale poorly. Other methods, including REVEAL \cite{weakestlink2023}, EIC-MATH \cite{mathreasoning2024}, and TableBench \cite{wu2025tablebench}, similarly depend on annotated intermediate steps or supervised training, incurring high annotation and maintenance costs. Reference-free and self-verification approaches, like Self-Check \cite{selfcheck} and SOCREVAL \cite{socreval}, reduce reliance on ground truth by comparing reasoning paths or probing chains without annotations via Socratic framework, respectively, but are limited by dialog complexity, susceptibility to faulty reference generation, and scalability to large tables. Likewise, CoVe \cite{cove} and related methods are constrained by prompt design and lack structured access to tabular data.


We argue that reasoning traces are an untapped resource for online verification. Like a teacher reviewing each step of a math solution, evaluators can assess output reliability by examining the logical consistency, factual grounding, and faithfulness of intermediate reasoning \cite{socreval}. In Table QA, where multiple valid solution paths exist, step-wise evaluation helps distinguish genuinely correct answers from coincidentally correct ones, especially in multi-hop or ambiguous queries. For instance, a single error in the multi-step retrieval for ``\textit{Which Queen album shares a release year with a 13x platinum Michael Jackson album?}'' can yield a plausible but incorrect result. Similarly, vague questions like ``\textit{Identify the sales trend}'' require understanding the model’s specific interpretation, often revealed only in its reasoning.

In this work, we propose a novel \textit{unsupervised online verification system} for tabular QA that leverages both the final output and the intermediate reasoning steps. Unlike prior methods, our approach does not rely on static ground-truth labels, but performs \textit{unsupervised, on-the-fly verification} of system output using the system’s own reasoning process. This enables real-time reliability assessment and allows incorrect or inconsistent outputs to be flagged for downstream correction or review. Our framework adopts a \textit{lightweight expert-based architecture} rather than a monolithic evaluator. Model-generated reasoning is decomposed into atomic steps and mapped to structured templates capturing operations and context. These templates are processed by tool-augmented experts such as symbolic checkers, execution engines, and rule-based validators, that assess each step’s logical consistency and factual grounding. Step-level results are aggregated into a final verification score, serving as a proxy for answer reliability. By operating directly over structured tabular data and avoiding supervised annotations, our method provides a scalable, unsupervised, and structure-aware solution for reasoning-based evaluation in Table QA.

\noindent \textbf{Contributions:}  
(1) We propose a scalable, extensible, unsupervised, and fully automated online verification framework to assess the correctness of LLM outputs via their intermediate reasoning. The system scales by offloading tabular data from prompts and using lightweight LLM experts, making it computationally efficient. Its modular design enables extensibility by allowing new experts to be added easily for diverse question types. It operates autonomously, requiring no training or human intervention. We use verification and evaluation interchangeably in this work.
(2) We introduce a flexible templating mechanism that decomposes reasoning into structured, context-aware representations, enabling lightweight experts to evaluate each step modularly.
(3) We demonstrate our framework's effectiveness on complex, multi-step table QA, significantly improving error detection over conventional output-only methods.
(4) Owing to its lightweight design, the system is highly resource-efficient and up to 9× faster than traditional reasoning-trace-based evaluation.
\section{Our Approach}
\begin{figure*}[ht]
\centering
\includegraphics[width=\textwidth]{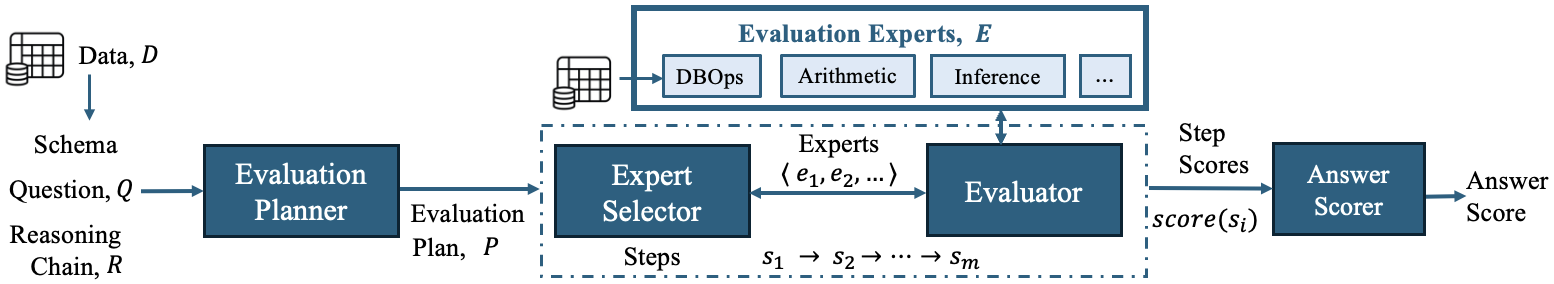}
\caption{Automated Unsupervised Experts-based Evaluation Pipeline Architecture}
\label{fig:arch}
\end{figure*}
This section presents a fully automated, domain-agnostic, unsupervised pipeline for evaluating the factual accuracy of LLM-generated answers. It leverages the model’s reasoning, e.g., Chain-of-Thought (CoT) rationale, to assess answers against tabular data stored externally in a database, without embedding the table in the prompt. Our pipeline in Figure~\ref{fig:arch} follows three sequential phases: \textbf{Plan}, \textbf{Select}, and \textbf{Evaluate} and operates zero-shot with standard LLMs via prompt engineering (Appendix~\ref{appendix:a}).



\subsection{Evaluation Planner}
LLM-generated reasoning chains are often complex, non-linear, and difficult to evaluate holistically, especially with limited or `simple' experts- evaluators that can reliably judge individual, simpler steps but not full answers. To address this, the first pipeline component, \emph{Evaluation Planner}, plays a crucial role by decomposing this reasoning into a standardized intermediate representation that explicitly captures its logical structure and all essential reasoning components. This allows downstream simple experts to assess the reasoning one atomic step at a time.


\emph{Evaluation Planner} is a prompt-driven LLM module instructed to generate a plan that preserves the logical flow, eliminates redundancy, and ensures each atomic step can be executed by 
available experts, despite their limited capabilities.
It takes as input: (i) the user query \( Q \), (ii) the LLM-generated reasoning chain \( R \), (iii) access constraints on the underlying data \( D \) (e.g., a tabular schema with column names and category values), and (iv) a description of expert capabilities. It outputs an \emph{Evaluation Plan} as a sequence of stepwise assertions:
$$\text{Evaluation Plan, } \mathcal{P} = \langle S_1, S_2, \dots, S_m \rangle$$
where each atomic step \( S_i \) is a tuple consisting of information that will be utilized in the subsequent steps for expert selection and execution. 
Each atomic step $S_i$ includes (i) a unique step identifier,  (ii) a natural language description of the task, (iii) inputs to the task which can be data $D$ or a set of previously executed steps, (iv) any underlying assumptions made during the processing  of this step in $R$, and (v) the expected output of the step.


Note that each atomic step is intended to compute one or more target variables. For example, the step \textit{``Calculate the mean temperature in the last 12 months''} aims to compute the variable \textit{meanTemp}. This information must be extracted from reasoning traces and recorded during evaluation. 
The extraction of variables and their corresponding values occurs across different phases of the evaluation process. In the planning phase, the output of step $S_i$ records the natural language description of each target variable along with its value, as available from the reasoning trace. In subsequent phases (e.g., expert selection and execution), this information is transformed into a structured format as variable-value pairs for evaluation. 
For step $S_i$, let $\mathcal{T}_i$ denote the set of target variables:
$$\mathcal{T}_i = \{v_1:(v_1^g, v_1^e), \; v_2:(v_2^g, v_2^e), \dots \}$$
where $v_k$ is the variable name, and $(v_k^g, v_k^e)$ are its generated and expected values, respectively. Note that $v_k$ and $v_k^e$ are extracted from the task description and reasoning trace during expert selection, while $v_k^g$ is produced during expert execution phase. To illustrate, consider the query \textit{`sales–profit correlation''} in Figure~\ref{fig:example}. The QA system returns \textit{`Weak correlation, 0.26''} along with a reasoning trace that includes selecting a correlation metric (e.g., Pearson) and interpreting 0.26 as weak—assumptions not explicitly stated in the query.


The \textit{Evaluation Planner} translates this reasoning trace into a structured evaluation plan composed of minimal, atomic steps. For instance, step $S_9$ corresponds to the task \textit{``Interpret Pearson Correlation Coefficient''}, specifying its input ($S_8$), relevant assumptions (e.g., 0.26 denotes a weak positive correlation), and expected output (\textit{``Interpretation: Weak Positive''}). Note that not all atomic steps have a concrete expected output. For example, both $S_1$ and $S_2$ include natural language descriptions of expected outputs. However, unlike $S_1$, which lacks an exact value in the reasoning trace, $S_2$ includes the expected mean value. This structured representation is crucial, as it allows downstream simple experts to evaluate each step independently, based on their capabilities and access constraints.

\subsection{Expert Selector and Evaluator}
Once the plan is structured into atomic steps, the next phase selects and executes appropriate experts for each step. We describe the available experts, their selection strategy, and their execution with the required inputs to reach the final decision.


\noindent \textbf{Experts:} Experts are the core of our verification process, evaluating individual steps. These experts are simple, lightweight and narrowly skilled, each designed to handle specific task types, and not necessarily perfect in execution. Our framework is intentionally designed to avoid reliance on highly specialized or large experts, emphasizing modularity and reusability over precision. This design makes our approach adaptable and extensible, supporting the integration of existing expert modules. The planner takes as input a list of experts along with their capabilities and generates a plan aligned with their available expertise. 

This work considers a finite set of simple experts \( E = \{e_1, \dots, e_n\} \), where each expert \( e_k \) is specialized in a specific atomic task and is accompanied by a description of its capabilities. An expert is invoked with a description of the \emph{operation} to perform, the corresponding \emph{arguments} and the target variables $(v_1, v_2,\ldots)$ from $\mathcal{T}_i$  to record expert-generated results in $(v_1^g, v_2^g,\ldots)$. While the expert set is designed to be extensible, the current work focuses on the following experts:
\textbf{DBOps} - generates and executes SQLs, refining filters using prior target variables, \textbf{Arithmetic} - computes numeric functions (e.g., \texttt{min}, \texttt{max}, \texttt{avg}) from input arguments, often using prior variables, \textbf{Inference} - draws conclusions using assumptions or general knowledge beyond other experts.

    
    
    
    
   

\noindent \textbf{Expert Selection:} After the plan is generated and atomic steps identified, each step $S_i$ undergoes Expert Selection followed by Evaluation in a sequential manner. Expert selection is conducted by an LLM using a prompt that takes as input: (i) the list of experts $E$, (ii) the current step tuple $S_i$, and (iii) \emph{operation} descriptions and related \emph{target variables} $\mathcal{T}$ for the steps listed as inputs to $S_i$. 
Based on this input, the LLM produces a minimal, optimized sequence of expert calls $\langle e_1, e_2, \dots \rangle$ to execute $S_i$, selecting one or multiple experts depending on the step's complexity.
For each selected expert $e_j$, the LLM generates the required inputs for invocation: (i) a clear \emph{operation} description, (ii) input \emph{arguments}, and (iii) the corresponding \emph{target variables} $v_k$ with their known expected values $v_k^e$ from the reasoning trace. Formally,
$$\mathcal{T}_i = \{v_1:(\cdot, v_1^e), \; v_2:(\cdot, v_2^e), \dots \}$$
where $\cdot$ indicates that the generated value is to be computed during expert execution.

\begin{figure}[!tbh]
\centering
\includegraphics[width=\columnwidth]{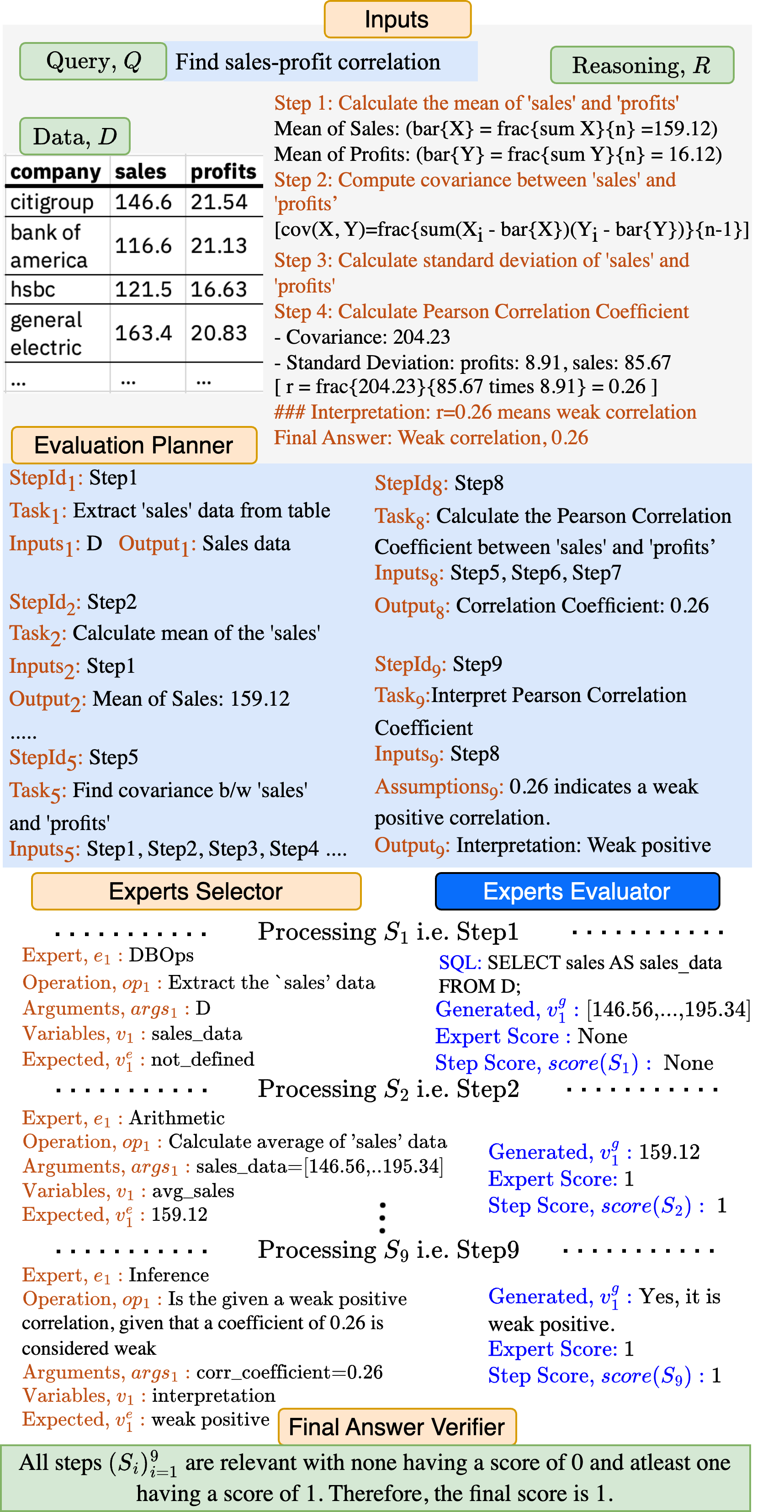}
\caption{Intermediate Outputs and System Workflow}
\label{fig:example}
\end{figure}

In Figure \ref{fig:example}, atomic steps $S_1$ to $S_9$ are executed sequentially, with the Expert Selector choosing a single expert for each step. Note that in the Expert Selector pane, \emph{op} denotes the \emph{operation} description, \emph{args} the input \emph{arguments}, and $v$ the \emph{target variables}. For example, in step $S_2$, the Expert Selector uses: (i) Capability descriptions of all experts (i.e., Arithmetic, DBOps, Inference), (ii) Entire Step tuple $S_2$, and, (iii) Context from expert selection of $S_1$ ( i.e. input of $S_2$). This context includes the \emph{operation} \textit{``Extract the `sales' data''} and the associated \emph{target variable} \textit{`sales\_data'}. 
Based on this, the Arithmetic Expert is assigned, producing: (i) \emph{Operation} as \textit{``Calculate average of `sales' data''}, (ii) \emph{Arguments} as \textit{`sales\_data'} with its values from $S_1$, and (iii) A new \emph{target variable} \textit{`avg\_sales'} along with its expected value of $159.12$.

\begin{table*}[ht]
\centering
\resizebox{0.95\textwidth}{!}{%
\begin{tabular}{|c|c|c|c|c|c|c|c|}
\hline
\textbf{Baseline}                  & \textbf{Input Setting} & \textbf{TPR} & \textbf{TNR} & \textbf{FPR} & \textbf{FNR} & \textbf{Accuracy (\%)} & \textbf{Running Time (Avg)}\\ \hline
\multirow{2}{*}{\textbf{BI-Bench}} & Only NL Answer         & 48.93      & 14.89       & 12.76       & 23.40       & 72.34     &   145 secs   \\ 

              & Reasoning + NL Answer & 36.17 & 27.65 & 0 & 36.17 & 72.34 &   320 secs\\ \hline
\textbf{Ours} & Reasoning + Answer    & 51.46 & 12.76 & 0 & 36.17 & 87.23 &   35 secs\\ \hline
\end{tabular}%
}
\caption{Performance Rates-True Positive (TPR), True Negative (TNR), False Positive (FPR), False Negative (FNR)}

\label{tab:my-table1}
\end{table*}

\noindent \textbf{Expert Execution \& Step Evaluation:} After expert selection, each expert $e_j$ is invoked with the \emph{operation} description, corresponding \emph{arguments}, and \emph{target variables} to record the generated results $v_k^g$. By default, the expert uses the expected values $v_k^e$ of all argument variables. This aligns with our objective of validating each step independently—if a value is specified in the reasoning trace $R$, it should be used for verification. If $v_k^e$ is unavailable (e.g., when $R$ omits intermediate results), the expert falls back to using $v_k^g$, assuming it may later be validated. For example, in Figure~\ref{fig:example}, the argument \textit{`sales\_data'} in step $S_2$ uses the value generated in step $S_1$ due to the absence of an expected value in $R$ (fallback behavior). In contrast, step $S_9$ uses the expected value of \textit{`corr\_coefficient'}, explicitly provided in $R$ and available from step $S_8$. Note that experts compute or infer the values of \emph{target variables} but do not validate them. To ensure verification, a default \textit{Comparator} is appended to each expert. This prompt-based module compares the generated ($v_k^g$) and expected ($v_k^e$) outputs for a given \emph{operation}, returning an evaluation score $\in \{1, 0, \text{None}\}$: 1 for a match, 0 for a mismatch, and \text{None} when validation is not possible (e.g., missing values).

After evaluating each expert’s output against the expected result using the comparator, the overall score for step $S_i$ i.e. $score(S_i)$ is defined as: $None$ if all expert scores are $None$, $0$ if any expert score is $0$, and $1$ otherwise. In Figure~\ref{fig:example}, each step uses a single expert, so $score(S_i)$ equals that expert’s score. Notably, for step $S_1$, the expert's score is $None$ because no expected value exists in the reasoning trace, reflecting validation uncertainty.

\subsection{Final Answer Verifier}



Once all atomic steps are evaluated, the final answer score is computed via a backtracking algorithm that uses the Evaluation Plan $\mathcal{P}$ and step scores $score(S_i)$. Starting from the final step $S_m$, the algorithm traces the input dependency chain in $\mathcal{P}$, including only the steps that directly influence the final output. The final score is \texttt{0} if any contributing step score is 0, \texttt{None} if all are \texttt{None} (reflecting uncertainty), and \texttt{1} otherwise (indicating plausible correctness), as shown in Figure~\ref{fig:example}. Inspired by \emph{program dependency analysis}~\cite{pdg}, this ensures that only essential computation paths influence the final evaluation, filtering out irrelevant or noisy reasoning steps common in LLM-generated plans, ensuring robust evaluation.

\section{Experiments}
\noindent \textbf{Dataset:} We evaluate on the TableInstruct dataset~\cite{wu2025tablebench} from TableBench, which includes real-world tabular QA spanning numerical reasoning, data analysis, and fact-checking. Each instance contains a table, a question, and an LLM-generated answer with reasoning steps (Figure~\ref{fig:example}), covering domains such as finance, sports, and movies. We randomly sampled 55 instances, balancing annotation effort, limited negative samples, and the high baseline runtime ($\approx$5 minutes per sample). Since TableInstruct was used to train a reasoning-based SFT model for Table QA, all samples initially have correct reasoning and answers (GT=1). To create a balanced set, we manually injected reasoning errors (e.g., incorrect calculations or data selection errors) into 20 random samples to simulate flawed reasoning and, in turn, incorrect outputs (GT=0) [refer Appendix \ref{appendix:a}].

\noindent \textbf{Baseline:} 
As a baseline, we use BI-Bench~\cite{bibench} which takes a question, a table, and an LLM-generated natural language response as inputs, and evaluates correctness across multiple dimensions in an unsupervised way.
It accesses tables via external tools i.e. no table embedding in prompt, operates without ground-truth labels, and is— to our knowledge—the only method that evaluates table QA in this setting, making it a suitable baseline for \textbf{RQ1}.
We reproduced BI-Bench using publicly available prompts and configurations. Since it requires a natural language answer contextualized by the question, we manually converted the final answers from our positive and constructed negative samples into the required format. All modules used Llama-4-Maverick-17B-128E-Instruct (Llama-4). BI-Bench reports a factual correctness score ($0 \le FC \le 1$); to match our criteria, where any incorrect reasoning step invalidates an answer, we map $FC < 1$ to $0$.

\noindent \textbf{Implementation:} 
The Evaluation Planner and Expert Selector use GPT-4o, while evaluation experts use Llama-4 and Mixtral-8x7B-Instruct-v01 (Mixtral) (see Appendix \ref{appendix:a}). Off-the-shelf models are used with prompts, and tabular data are loaded into MySQL for scalability. Accuracy is measured against ground truth on 47 samples (30 positive, 17 negative); the rest failed due to errors in Text2SQL execution shared by baseline and our method.

\subsection{Results}
We study two research questions:
\textbf{RQ1:} How do reasoning steps improve unsupervised evaluation of complex table-based answers?
\textbf{RQ2:} How robust is our approach across different experts?

To address \textbf{RQ1}, we compare our reasoning-driven evaluation approach with the baseline BI-Bench~\cite{bibench}, which does not explicitly leverage reasoning steps. We also conduct a supplementary experiment where BI-Bench is minimally modified to include reasoning by appending the steps to the final answer. These setups allow us to assess both the effectiveness of incorporating reasoning and the impact of how it is utilized. 


BI-Bench evaluates a final answer by implicitly reconstructing the reasoning behind it for complex, table-based questions. We test BI-Bench in two settings: (1) using only the required inputs—the question, table, and NL answer—which achieves 72.34\% accuracy, and (2) appending the reasoning steps to the NL answer as a narrative, which also yields 72.34\% accuracy (see Table~\ref{tab:my-table1}). While overall accuracy remains the same, the second setting shifts the classification pattern: true negatives and false negatives increase, while true positives and false positives decrease. This reflects a more conservative evaluation, emphasizing the rejection of incorrect answers—a desirable property in applications where false positives are costly, such as customer-facing systems. Although adding reasoning steps to BI-Bench does not improve overall accuracy, it encourages more cautious evaluation without sacrificing correctness.
Our approach goes further by systematically using reasoning to guide evaluation, achieving higher accuracy (87.23\% vs. 72.34\%). Like BI-Bench, it yields zero false positives, maintaining conservative and precise rejection of incorrect answers. Unlike the baseline, it substantially increases true positives (51.46\% from 36.17\%) while reducing true negatives (12.76\% from 27.65\%). These results show that reasoning is effective only when applied in a structured, principled way, providing essential context for identifying inconsistencies or flawed logic that final-answer-only evaluation may miss.
For \textbf{RQ2}, we assessed our pipeline with two different evaluation experts, Llama-4 and Mixtral, which differ in size and, consequently, their task handling capability. Both were run using the same prompts and configurations. Using Mixtral as the experts, only 34 samples (22 positive, 12 negative) could be evaluated due to a higher rate of invalid SQL generations with the smaller model. Accordingly, Table~\ref{tab:my-table} reports metrics for these successfully processed samples to ensure a fair comparison. Using Llama experts, our pipeline achieved 88.24\% accuracy, while Mixtral experts reached 85.29\%, both exceeding the baseline (73.53\%) and correctly identifying answers without producing false positives. This demonstrates the robustness of our framework across different LLMs, with only minor performance variation as model size decreases, and highlights the effectiveness of reasoning-guided evaluation in unsupervised settings. The results also indicate that relatively lightweight experts can perform effectively, provided they are capable of handling their designated tasks, and hence, removing the need for extremely large models. Combined with the absence of ground-truth requirements, this makes our approach a practical and scalable solution for evaluating QA systems on large tabular data, even with limited computational resources.
\begin{table}[t]
\centering
\resizebox{\columnwidth}{!}{%
\begin{tabular}{|c|c|c|c|}
\hline
\textbf{Baseline}                  & \textbf{Model Setting}            & \textbf{Input Setting}              & \textbf{Accuracy} \\ \hline
\multirow{2}{*}{\textbf{BI-Bench}} & \multirow{2}{*}{llama} & Only NL Answer                      & 73.53\%           \\ 
 &                      & Reasoning + NL Answer & 79.41\% \\ \hline
\multirow{2}{*}{\textbf{Ours}}     & llama Experts          & \multirow{2}{*}{Reasoning + Answer} & 88.24\%         \\ 


 & Mixtral Experts &                       & 85.29\% \\ \hline
\end{tabular}%
}
\caption{Performance with different Experts}
\label{tab:my-table}
\end{table}

\noindent \textbf{Timings:} 
BI-Bench takes $\approx$145–320s per sample depending on input format and response complexity, while our system averages about 35s, delivering a speedup enabling real-time on-premise use.



\noindent \textbf{Robustness of Planner and Selector:} We manually evaluated the Planner and Expert Selector on all 47 RQ1 samples by reviewing generated plans and assigned experts. Human assessment confirmed that the plans’ logical flow closely aligned with the input reasoning chains, with no extraneous steps, and that redundant steps were effectively excluded. In two cases (GT=1), the planner missed the expected output of the first step, but the fallback mechanism still led to correct final classification, showing system robustness. Expert Selector consistently assigned suitable experts, atmost two per step which successfully evaluated the reasoning.




\section{Limitations and Future Work}
Due to the lack of benchmarks with negative samples, we manually injected errors into reasoning traces to simulate failures. While effective, this limits diversity and constrains test set size. Currently, the framework handles only tabular data, excluding image-based or multi-modal inputs. Future work includes creating richer benchmarks and enabling autonomous error detection and correction.

\section{Conclusion}
We propose a fully automated, domain-agnostic, and unsupervised framework for evaluating the factual accuracy of LLM-generated responses. The modular design employs extensible lightweight experts to assess atomic reasoning steps in complex multi-hop, table-based questions, enabling solution-guided verification. Built for scalability, the framework efficiently handles large tabular datasets common in real-world settings. Experiments show that incorporating reasoning significantly improves accuracy and speed over baseline methods.

\clearpage
\bibliography{aaai2026}
\clearpage
\newpage
\appendix
\section{Appendix}
\label{appendix:a}

\begin{figure}[h]
\centering
\includegraphics[width=\columnwidth]{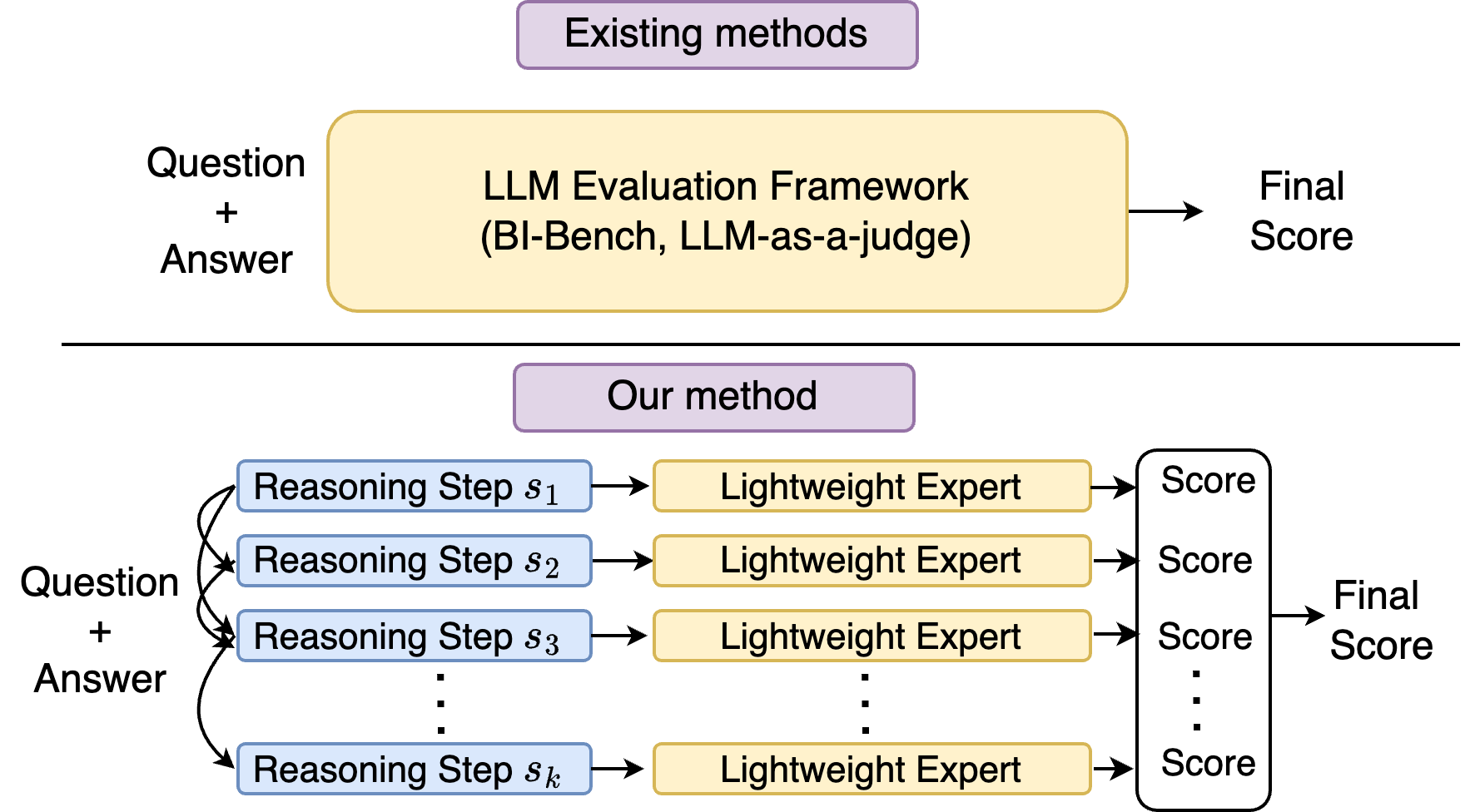}
\caption{An overview of our thoughts-driven evaluation framework}
\label{fig:intro}
\end{figure}

Figure \ref{fig:intro} introduces an overview our evaluation framework which uses intermediate reasoning steps to evaluate LLM generated answers to table-based questions. 

\subsection{Dataset}
We conduct our experiment on the training data proposed in the recent TableBench work~\cite{wu2025tablebench} known as TableInstruct. Since the TableInstruct dataset is used to train TableLLM (a supervised fine-tuned model for table-based QA using reasoning), all samples feature correct reasoning and answers, making them positive samples (Ground Truth, GT=$1$). To create a balanced evaluation dataset for testing our approach, we manually introduced errors into the reasoning steps of 20 randomly selected samples (out of 55). We introduced issues such as incorrect numerical calculations or data selection mistakes to simulate flawed reasoning and, in turn, incorrect outputs (GT=$0$). Representative dataset samples are included later in Section~\ref{samples} for reference.

The complete set of test samples, along with their corresponding ground truth annotations, is available at  
\url{https://anonymous.4open.science/r/Verification-of-Thoughts/data.json}.

\subsection{Baseline Implementation}
As a baseline, we employ BI-Bench~\cite{bibench}, a recent unsupervised evaluation framework designed for assessing tabular question answering systems. Other related work mentioned in Introduction section either rely on supervision, fail to scale to realistic table sizes, or ignore step-level reasoning, limiting their use as baselines.

We reproduced the BI-Bench baseline using the publicly available prompts. Since BI-Bench expects a natural language answer with context from the question, we manually converted the final answers from our selected positive and constructed negative samples into the required NL format to serve as its input. For fair comparison, we used the Llama-4-Maverick-17B-128E-Instruct language model across all BI-Bench modules, with decoding settings fixed as: greedy with repetition penalty of 1.02, temperature as 0 and a maximum token limit of 4096. We used MySQL database engine to store the target tabular data related to each test sample. BI-Bench reports a factual correctness score ($FC$) between 0 and 1. To align with our evaluation criteria, where any incorrect reasoning step renders the answer incorrect, we treat a $FC$ score $< 1$ as $0$ for the baseline.

\subsection{Experiment Setup}
Our experimental setup includes the following settings:
\begin{itemize}
    \item For Evaluation planner and Expert selector, we use typical commercial closed-source LLM GPT-4o with decoding settings fixed as: greedy, rep. penalty of 1.02, temp. as 0.2 and a max. token limit of 4096.
    \item We use two evaluation experts: Llama-4-Maverick-17B-128E-Instruct (Llama-4) and Mixtral-8x7B-Instruct-v01 (Mixtral), both configured with greedy decoding, rep. penalty 1.02, temp. 0, and a 4096 token limit. Although these models can be fine-tuned for specific tasks to achieve expert-level performance, we relied solely on prompting to guide their behavior, enabling a fair comparison of their effectiveness as evaluation experts. 
    \item To ensure scalability with large tables, each test sample's target data is automatically loaded into MySQL database before any further processing. 
    \item We compute accuracy as the fraction of test cases where a method's output matches the ground truth.
\end{itemize}

Additionally, the prompts used in our pipeline are listed below to aid reproducibility.

\onecolumn

\begin{tcolorbox}[colback=gray!5!white,colframe=gray!75!black,title=Evaluation Planner]
You are an intelligent planner that converts high-level reasoning steps into a structured sequence of atomic evaluation steps. Given a set of Reasoning Steps and the associated table schema, your task is to decompose the reasoning into a detailed Evaluation Plan. Each atomic step must be solvable independently using one of the following tools:\\
1. ArithmeticEval: For math operations such as min, max, average, etc. on input variables.\\
2. DBOpsEval: For operations requiring table access to identify column or row values from the table.\\
3. InferenceEval: For drawing conclusions based on the given context or general world knowledge which is not solvable or verifiable by rest of the tools.\\

Instructions:\\
* Parse the given Reasoning Steps and generate a list of atomic steps in the same logical sequence.\\
* The generated Evaluation Plan must be optimal, containing the minimum number of atomic steps absolutely required to evaluate the overall reasoning correctly.\\
* Each atomic step must:\\
\hspace*{1.5em}* Be minimal and focused on a single operation.\\
\hspace*{1.5em}* Be solvable using one of the available tools.\\
\hspace*{1.5em}* Preserve the order and logic of the original reasoning.\\
\hspace*{1.5em}* Stay within the boundaries of the provided information — do not introduce new logic.\\
\hspace*{1.5em}* Avoid repeating or re-executing any operation already performed in a previous step. Each step should build incrementally on earlier results.\\
\hspace*{1.5em}* Only DBOpsEval tool can take table as an input. Use DBOpsEval only when absolutely necessary. Avoid using it for derived or computed values.\\
\hspace*{1.5em}* Even if specific information is explicitly stated in the reasoning as having been extracted from the table, it must still be retrieved using the DBOpsEval tool. The goal is to validate all details through the evaluation process. Do not assume any data without extracting it from the table, even if it appears to be already known or mentioned.\\
\hspace*{1.5em}* Capture the assumptions available only in the given reasoning step on the basis of which step $<output>$ is generated.\\
\hspace*{1.5em}* Skip including any atomic step with the goal of only identifying a table column.
\noindent* For each atomic step:\\
\hspace*{1.5em}* Write a detailed $\langle$text$\rangle$ that clearly and comprehensively explains the atomic task in natural language. Describe what the task involves and specify the exact phrases or wording that are expected to appear in the <output> step.\\
\hspace*{1.5em}* Assign a unique \verb|`stepid`| as step\_N.\\
\hspace*{1.5em}* Additionally, extract and tag the following:\\
\hspace*{2em}*\verb|`<inputs>`|: List all inputs used in this step. These may be:\\
\hspace*{3em}*\verb|`table`| (if directly using the schema, or specified input values with their source in table)\\
\hspace*{3em}*\verb|`step\_N`| (if derived from an earlier atomic step)\\
\hspace*{2em}*\verb|`<assumptions>`|: List any new assumptions made in this step. For each, provide a source:\\
\hspace*{3em}*\verb|`question`| — if it comes from the user’s question, not the table or its schema.\\
\hspace*{3em}*\verb|`commonsense`| — if it comes from general world knowledge\\
\hspace*{2em}*\verb|`<output>`|: Clearly state the expected output of **this step only**. Include the resulting expected output values also, if available.\\
\noindent* Use \verb|[ENDREPLY]| as the completion marker.\\
\noindent* Do not generate any extra explanation or commentary.\\
\noindent* Stick to the given information only.\\
\noindent* Do not explain your answer.
\end{tcolorbox}

\begin{tcolorbox}[colback=gray!5!white,colframe=gray!75!black,title=Evaluation Planner (contd.)]
Output Format:\\
Return the result in the following XML-style format:
\begin{lstlisting}[language=XML, basicstyle=\ttfamily\small, numbers=none]
<steps>
  <step>
    <stepid>step_N</stepid>
    <text>Step description</text>
    <inputs>
      <input>Input source 1</input>
      <input>Input source 2</input>
    </inputs>
    <assumptions>
      <assumption source="question">...</assumption>
      <assumption source="commonsense">...</assumption>
    </assumptions>
    <output>Output description</output>
  </step>
  ...
</steps>\end{lstlisting}

Table Schema: $\{schema\}$\\
Question: $\{question\}$\\
Reasoning Step: $\{reasoning\}$\\

Response: \verb|[STARTREPLY]|
\end{tcolorbox}

\begin{tcolorbox}[colback=gray!5!white,colframe=gray!75!black,title=Comparator]
You are a logical and factual equivalence evaluator.\\

Goal: For the given Task, compare the two input statements and determine whether they convey the same factual and logical information.\\
Treat values as equivalent if they are semantically identical, even if their data types differ (e.g., list of integer [1326], list of string["1326"], string "1326", integer 1326, json \{json\_ex\} should be treated as equal if they represent the same concept). Treat values as equivalent if either of them lack measuring unit but the value is same (e.g., 58 million and 58 are equivalent). \\
\\
Instructions:\\
\\
1. Return 1 if both statements are logically and factually equivalent, considering data type-insensitive semantic meaning.\\
2. Return 0 if the meaning or logical implication differs in any way.\\
3. Do not provide explanations, reasoning, or any other output beyond the final answer.\\
4. Do not generate examples or additional commentary.\\
5. Always return the result, wrapped in $<$answer$>$ tags.\\
6. Always end your response with [ENDREPLY].\\

Task: $\{task\}$\\
Statement 1: $\{stmt1\}$\\
Statement 2: $\{stmt2\}$\\

Score:  \verb|[STARTREPLY]|
\end{tcolorbox}

\begin{tcolorbox}[colback=gray!5!white,colframe=gray!75!black,title=Tool Selector]
You are given a Chain-of-Thought (CoT) reasoning step along with its context, including inputs, assumptions, expected output and the type of operation involved. Your task is to:\\
1. Identify the minimal and necessary sequence of specialized tools required to complete only the current reasoning step.\\
2. Plan the tool sequence in a way that maximizes reuse of existing output variables from the Prior Reasoning Steps. Avoid recalculating what has already been derived unless necessary.\\
3. Exclude any redundant or unrelated operations not essential to this reasoning step.\\
4. For each tool used:
\begin{itemize}[label=--]
    \item Define its task.
    \item List its input variable(s) using table or using outputs from prior steps (if any). Prefer using variable names from Prior Reasoning Steps wherever applicable.
    \item Identify and list any contextual assumptions present in the input assumptions. Do not include the source of the input. If there are no assumptions, record it as empty.
    \item Assign unique names to new output variable(s). Ensure no duplicate variable names are used throughout the process.
    \item Provide the expected output for each identified output variable if explicitly given, otherwise use "not\_defined".
\end{itemize}
Available Tools:\\
1. ArithmeticEval: Performs math operations like min, max, averages, etc.\\
2. DBOpsEval: Handles data operations like filtering, sorting, aggregation.\\
3. InferenceEval: Draws conclusions based on the given context or general world knowledge which is not solvable or verifiable by rest of the tools.\\

Output Format for Tool Sequence:
\begin{lstlisting}[language=XML, basicstyle=\ttfamily\small, numbers=none]
<tools>
    <tool>
        <name>toolname</name>
        <task>task description</task>
        <input>input1</input>
        <input>input2</input> <!-- optional -->
        <assumptions>assumptions<assumptions>
        <output>
            <name>output_variable_name</name>
            <expected_value>expected value or "not_defined"</expected_value>
        </output>
        <!-- Additional output blocks if needed -->
    </tool>
    <!-- Additional tool blocks if needed -->
</tools>
\end{lstlisting}
Instructions:\\
1. Use only the specified XML format.\\
2. End your response with \verb|[ENDREPLY]|.\\
3. Do not include any extra explanation.\\

Reasoning Step: $\{atomic\_step\}$\\
Inputs: $\{inputs\}$\\
Assumptions: $\{assumptions\}$\\
Operations: $\{operations\}$\\
Expected Outputs: $\{outputs\}$\\
Prior Reasoning Steps: $\{executed\_tool\_history\}$\\
Response: \verb|[STARTREPLY]|
\end{tcolorbox}

\begin{tcolorbox}[colback=gray!5!white,colframe=gray!75!black,title=Text2SQL]
You are a SQL generation assistant. Your task is to generate a valid MySQL-compatible SQL query based on the user's natural language question and the related context. You are given:\\
1. A fully qualified table name.\\
2. The schema of the table (including column names and types)\\
3. A list of required Output Variables (which should appear in the SELECT clause using AS)\\

Use the following context:\\

Table Name: $\{table\_name\}$\\
Schema:\\
$\{table\_info\}$\\

User Question:\\
$\{input\}$\\
Context:\\
$\{context\}$\\
Output Variables:\\
$\{output\_variables\}$\\

Instructions:\\
1. Use the table name and column names exactly as provided.\\
2. For string/categorical values, enclose them in single quotes `value'; do not quote numeric values.\\
3. Use appropriate SQL clauses (WHERE, GROUP BY, ORDER BY, LIMIT, etc.) as needed to accurately answer the question.\\
4. Always enclose all column names with spaces in backticks (e.g., \verb|`column name`|).\\
5. If output variables are provided, include them in the SELECT clause using the format: column\_name AS output\_variable.\\
However, if the query uses SELECT *, do not list or alias any output variables in the query using AS clause.\\
6. Always accompany aggregated query or subquery with a relevant GROUP BY clause in the generated SQL query.\\
7. Any value as "not\_defined" or "None" in the available context should not be considered while generating SQL.\\
8. Do not make assumptions about column semantics beyond what is specified in the schema.\\
9. The query should work in a MySQL environment.
10. Return only the SQL query.\\
11. End the response with \verb|[ENDREPLY]| marker.\\

SQL: \verb|[STARTREPLY]|
\end{tcolorbox}

\begin{tcolorbox}[colback=gray!5!white,colframe=gray!75!black,title=Arithmetic Expert]
You are an arithmetic solver. Given the input variables and their assigned values, solve the task given below using basic arithmetic operations.\\
Strictly follow the guidelines given below.\\

Guidelines:\\
1. Solve the given task using the provided input variable values.\\
2. Do not include the steps or explanation.\\
3. Do not generate any additional input-output data samples.\\
4. Always return your answer in specified output format using output variable names.\\
Output variable names: $\{output\_varnames\}$ \\
Output Format:
\begin{lstlisting}[language=XML, basicstyle=\ttfamily\small, numbers=none]
<ans> 
  <var>
    <name>name1</name>
    <val>val2</val>
  </var>
  <var>
    <name>name2</name>
    <val>val2</val>
  </var>
</ans> \end{lstlisting}
5. End your response with  \verb|[ENDREPLY]|.\\
Task: $\{task\}$\\
Input: $\{input\_variables\}$ \\
Output:  \verb|[STARTREPLY]|
\end{tcolorbox}

\begin{tcolorbox}[colback=gray!5!white,colframe=gray!75!black,title=Inference Expert]
You are an inference expert. Given a task and its corresponding context, identify the most logical and concise conclusion based strictly on the provided information.
Return the conclusion using the exact output format specified below. Use the given variable names exactly as provided. Do not provide explanations. Keep answers short and avoid unsupported assumptions. Always end your response with [ENDREPLY]. 

Output format:
\begin{lstlisting}[language=XML, basicstyle=\ttfamily\small, numbers=none]
<ans> 
  <var>
    <name>var_name1</name>
    <val>val1</val>
  </var>
  <var>
    <name>var_name2</name>
    <val>val2</val>
  </var>
</ans>\end{lstlisting}

Task: $\{task\}$\\
Context: $\{context\}$\\
Output variable names: $\{output\_variables\}$\\
Response: \verb|[STARTREPLY]|
\end{tcolorbox}

\section{Representative Test Data Samples}
\label{samples}

\subsection{Positive Sample from dataset}
We present a sample from our test set where the ground truth label is 1. In this case, the reasoning is accurate, resulting in the correct answer.\\

\begin{lstlisting}[language=json]
{
  "id": "1-pos",
  "qtype": "NumericalReasoning",
  "qsubtype": "Multi-hop NumericalReasoing",
  "table": {\"columns\": [\"Year\", \"Builder\", \"Works no.\", \"NGR no.\", \"Class H no.\", \"Class H2 no.\"], 
  \"data\": [[\"1901\", "D\"ubs", \"4060\", \"170\", \"-\", \"227\"], 
           [\"1901\", "D\"ubs", \"4063\", \"173\", \"-\", \"228\"], 
           [\"1902\", "D\"ubs", \"4117\", \"175\", \"-\", \"229\"], 
           [\"1902\", "D\"ubs", \"4271\", \"217\", \"-\", \"230\"], 
           [\"1903\", "D\"ubs", \"4325\", \"240\", \"-\", \"231\"], 
           [\"1901\", "D\"ubs", \"4047\", \"157\", \"240\", \"329\"], 
           [\"1902\", "D\"ubs", \"4273\", \"219\", \"294\", \"330\"], 
           [\"1903\", "D\"ubs", \"4315\", \"230\", \"305\", \"331\"]]}",
  "question": "What is the difference between the maximum 'Works no.' in the latest year and the minimum 'Works no.' in the earliest year?",
  "response": "1. Identify the latest year and the earliest year:
   - Years: 1901, 1902, 1903
   - Latest: 1903, Earliest: 1901

  2. Max 'Works no.' in 1903:
   - 4325, 4315 => max = 4325

  3. Min 'Works no.' in 1901:
   - 4060, 4063, 4047 => min = 4047

  4. Difference:
   - 4325 - 4047 = 278

  Final Answer: 278"
  "GT": 1,
  "nlg_final_answer": "278 is the difference between the maximum 'Works no.' in the latest year and the minimum 'Works no.' in the earliest year."
}
\end{lstlisting}
\subsection{Negative Sample from dataset}
The following negative sample (label 0) form our test set has flawed reasoning, with a miscalculation in Step 4 leading to an incorrect answer.\\

\begin{lstlisting}[language=json]
{
  "id": "1-neg",
  "qtype": "NumericalReasoning",
  "qsubtype": "Multi-hop NumericalReasoing",
  "table": {\"columns\": [\"Year\", \"Builder\", \"Works no.\", \"NGR no.\", \"Class H no.\", \"Class H2 no.\"], 
  \"data\": [[\"1901\", "D\"ubs", \"4060\", \"170\", \"-\", \"227\"], 
           [\"1901\", "D\"ubs", \"4063\", \"173\", \"-\", \"228\"], 
           [\"1902\", "D\"ubs", \"4117\", \"175\", \"-\", \"229\"], 
           [\"1902\", "D\"ubs", \"4271\", \"217\", \"-\", \"230\"], 
           [\"1903\", "D\"ubs", \"4325\", \"240\", \"-\", \"231\"], 
           [\"1901\", "D\"ubs", \"4047\", \"157\", \"240\", \"329\"], 
           [\"1902\", "D\"ubs", \"4273\", \"219\", \"294\", \"330\"], 
           [\"1903\", "D\"ubs", \"4315\", \"230\", \"305\", \"331\"]]}",
  "question": "What is the difference between the maximum 'Works no.' in the latest year and the minimum 'Works no.' in the earliest year?",
  "response": "1. Identify the latest year and the earliest year:
   - Years: 1901, 1902, 1903
   - Latest: 1903, Earliest: 1901

  2. Max 'Works no.' in 1903:
   - 4325, 4315 => max = 4325

  3. Min 'Works no.' in 1901:
   - 4060, 4063, 4047 => min = 4047

  4. Difference:
   - 4315 - 4047 = 268

  Final Answer: 268"
  "GT": 0,
  "nlg_final_answer": "268 is the difference between the maximum 'Works no.' in the latest year and the minimum 'Works no.' in the earliest year."
}
\end{lstlisting}

\end{document}